\documentclass[10pt,a4paper,onecolumn]{article}
\usepackage[margin=18mm,top=21mm,bottom=20mm,headheight=21pt,headsep=5mm,footskip=10mm]{geometry}
\usepackage{fontspec,graphicx,xcolor,booktabs,amsmath,titlesec,caption}
\usepackage[protrusion=true,expansion=false]{microtype}
\definecolor{blueink}{HTML}{164B79}
\definecolor{slate}{HTML}{475568}
\definecolor{ink}{HTML}{161C24}
\usepackage[unicode,colorlinks=true,linkcolor=blueink,urlcolor=blueink,citecolor=blueink,bookmarksnumbered=true]{hyperref}
\titleformat{\section}{\fontsize{14}{15.3}\selectfont\bfseries\raggedright\color{ink}}{\textcolor{blueink}{\thesection.}}{.45em}{}
\titleformat{\subsection}{\fontsize{11.3}{12.5}\selectfont\bfseries\raggedright\color{blueink}}{}{0pt}{}
\titlespacing*{\section}{0pt}{12pt plus 1pt minus 1pt}{5pt}
\titlespacing*{\subsection}{0pt}{8pt plus 1pt minus 1pt}{3pt}
\newcommand{\refitem}[1]{\par\noindent\hangindent=1em\hangafter=1 #1\par\vspace{2.2pt}}
\begin{document}
\color{ink}
\hypersetup{pdftitle={Exploring Simple Emergent Intelligence through Organic Learning},pdfauthor={Kristofher Sergio Muñoz Rojas, Sergio Francisco Aguilera Marinovic, Enrique Antonio Lorca Ponce},pdfsubject={Organic Learning, Stage 1}}
\thispagestyle{empty}
\vspace*{14mm}
\begin{center}
{\fontsize{26}{30}\selectfont\bfseries Exploring Simple Emergent Intelligence\\through Organic Learning\par}
\vspace{8mm}
{\fontsize{11.2}{14}\selectfont Kristofher Sergio Muñoz Rojas\qquad Sergio Francisco Aguilera Marinovic\qquad Enrique Antonio Lorca Ponce\par}
\vspace{22mm}
\begin{minipage}{.83\linewidth}
\begin{center}
{\fontsize{15}{18}\selectfont\bfseries Abstract}
\end{center}
\vspace{2mm}
\fontsize{12}{16.2}\selectfont
\noindent The strongest AI models today use paradigms which result in optimized performances for a narrow scope, which hinders the potential of real world robotic applications, but real brains can achieve a wider scope of tasks with biological architectures. We explore if this concept of emergent biological capabilities is what allows an architecture to improve generalization and at what scale can we expect hints of emergence. We built a learner from the parts of a simple nervous system with a focus on the hearing and vision architecture of primitive species, simulated as a simple static robot head, born with movements initially uncalibrated and living in a simulated room where three targets walk and talk. After one hour of life or more, it accurately follows whoever is talking by coordinating hearing and vision with a gaze on target of 0.39 whereas a typical controller in similar settings would hold a steady 0.45 and an RL PPO agent scores 0.41. The main gain for a small performance decay in perfect settings can be seen in sense sabotage experiments: if vision is removed suddenly performance does not drop and if audio channels are swapped the performance recovers within two hours in ten lives out of ten, versus PPO that recovers within 12 hours and only half of the time (a classic controller would not recover at all). We also observed that this ability to adapt tracking is present at a scale of 244+ units similar to \textit{C.~elegans} (302), thus making it possible to scale complexity systematically according to generalization capabilities of bigger species as a feature moving forward.
\end{minipage}
\end{center}
\twocolumn
\section{A test of self-calibration}
A speaker walks to a robot’s left. The camera registers movement on this side, and the two microphones pick up a characteristic difference in sound level. Now exchange the microphone channels. The very pattern that used to turn the robot towards the speaker will turn it away. How could the robot discover its mistake if nobody tells it where the speaker is?

The moving speaker supplies a clue. Each time the robot sees movement while it hears speech, it has a chance to associate the new sound pattern with a place in view. Any one pairing can be misleading. In our experiment three targets walk around the room, and only one speaks at a time. The test is whether enough useful pairings accumulate for the robot to find the speaker later, in the dark.

\subsection{Why vision can teach hearing}
In the barn owl, neurons tuned to different sound directions form a map of auditory space (Knudsen \& Konishi 1978). Growth poses a calibration problem. A sound reaches its two ears with differences in timing and level that depend on the geometry of its head. How does the nervous system learn which pattern of differences belongs to which location?

Prism experiments separate what the owl sees from what it hears. Prisms displace the visual scene while the acoustic cues at the ears remain the same. In young owls, the direction assigned to a sound shifts towards its displaced visual location (Knudsen \& Knudsen 1989). We reverse the intervention by changing what reaches the microphones while leaving the image intact. In both cases the two senses disagree about where an event occurred.

Rucci, Tononi \& Edelman (1997) and Rucci, Edelman \& Wray (1999) studied the alignment of sensory maps in simulation and on a robotic head. A signal indicating that a target had reached the centre of gaze gated learning. We ask whether the head can instead learn from events anywhere in view. That distinction matters most when its existing calibration directs the eye away from the speaker.

\begin{figure*}[t]
\centering
\includegraphics[width=0.78\linewidth]{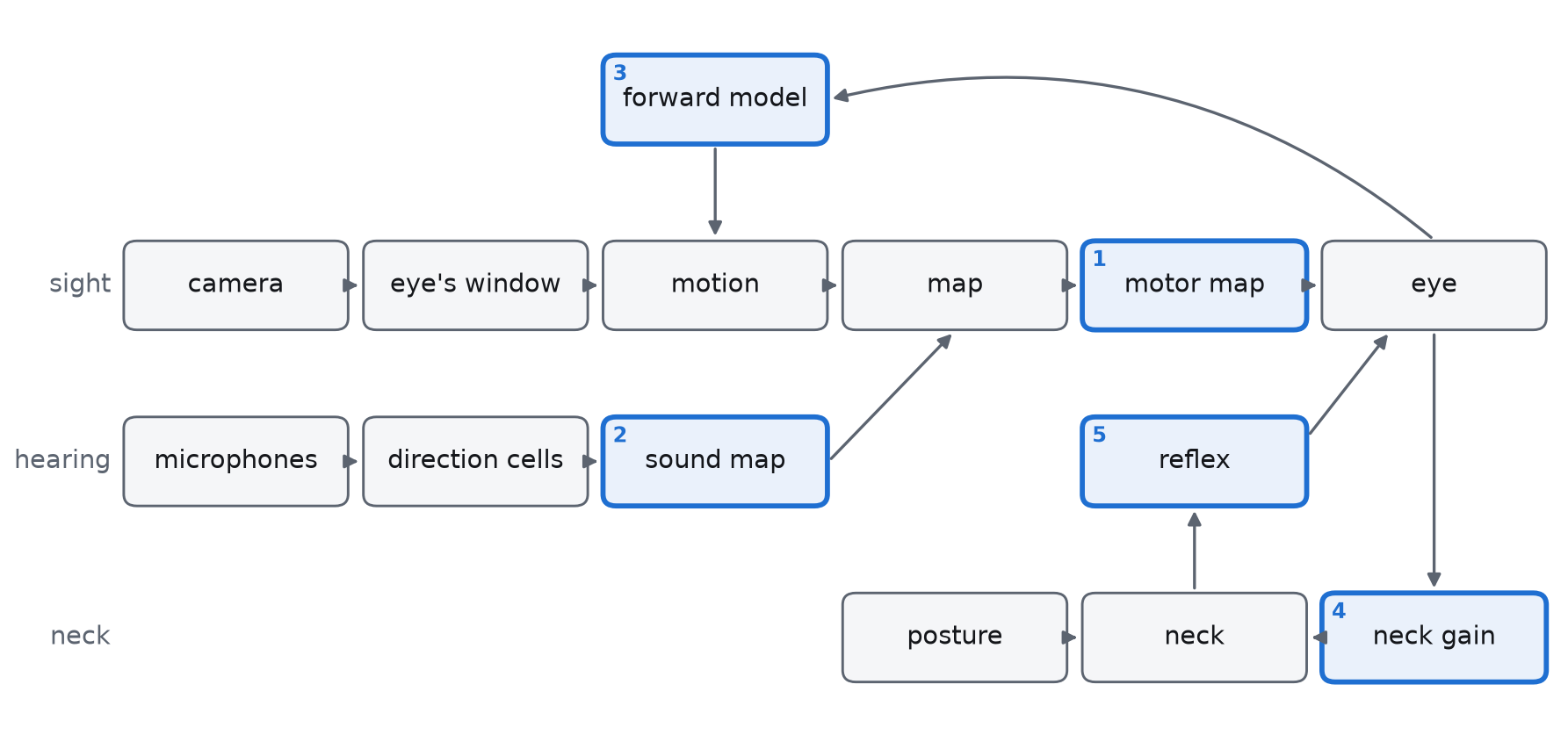}
\caption{How the head learns from its own movements. The grey components are specified in advance. The motor map (1) learns how far to turn. The sound map (2) learns which direction a sound indicates. The forward model (3) predicts image motion. The neck learns how far its commands turn the head (4), and the stabilising reflex (5) learns how far to turn the eye back.}
\end{figure*}
\subsection{What we mean by emergence}
Stage 1 of our Organic Learning project isolates one ability, turning towards a speaker. We supply the circuits that select a location and move the eye and neck. To follow a voice, the head must discover which direction a pattern at the microphones indicates and which motor commands will bring that direction into view.

We call the ability emergent within this architecture if it is absent initially, develops without a teaching signal that specifies success at the task, and extends to unfamiliar rooms and changes in the senses or body. This definition gives us a way to test the claim. A head that merely responds to sound could turn just as often when it hears an unrelated room. A calibrated head should spend more time looking at the actual speaker.

We test these two parts separately. Reversing the microphones changes what a sound means while leaving movement intact. Weakening a motor changes how far a command moves the head while leaving hearing intact. A separate experiment asks how the size of the maps affects what the head can learn in a fixed time.

\section{How the head learns}
The head sits on a stationary base. Its neck can pan and tilt at up to 60° per second. A movable 60° × 40° window within a 113° × 80° camera image acts as the eye. Two microphones sit 18 cm apart. Every 50 ms, the head samples the scene and updates its activity.

The model has 244 units, each represented by a single activity value. We count 160 positions in the visual map, 32 frequency channels across the two microphones, 32 units that combine those channels and 20 motor and prediction units. This count describes the architecture. It excludes the cost of rendering the scene and processing raw sensory signals.

We model each unit as a firing rate updated once per step. This lets us follow how activity changes across a population as the eye and neck move. It leaves out the timing of individual spikes and the diversity of real neurons. Even in a small nervous system such as that of Caenorhabditis elegans, recordings show both graded electrical responses and calcium spikes (Goodman et~al.~1998, Liu et~al.~2018). We use unit counts to compare versions of our model. The same count in an animal would have a different biological meaning.

\subsection{How a sound becomes a direction}
Consider a speaker 10° to the left of the head. If the eye looks straight ahead, the speaker appears to the left of the image centre. If the eye turns 20° left, the same speaker appears 10° to the right of centre. The microphones have stayed still. A useful sound map must associate both views with the same bearing.

In the primate superior colliculus, a midbrain structure involved in orienting, the region of space in which a neuron responds to sound can shift as the eyes move (Jay \& Sparks 1984). We implement this observation with a simple coordinate transformation. The head adds the angle of the eye in its orbit to the location of visual change in the eye’s window. Both views of the speaker in our example therefore give a bearing of 10° left.

We build in that transformation. The head still has to learn which combinations of microphone signals predict activity at each of 30 bearings. This separation allows a sound heard while looking left to guide a later movement when the eye is looking right.

Mammals use differences in both sound level and arrival time between the ears to estimate direction (Grothe, Pecka \& McAlpine 2010). The standard head starts with level alone. Each microphone supplies 16 frequency bands from 150 to 7,900 Hz. In each band the head measures how much louder the sound is at one ear than at the other.

Each of 32 auditory units receives a different, fixed random mixture of these differences. This choice draws on random convergence in the fruit fly’s mushroom body, where combinations of inputs represent odours (Caron et~al.~2013). We borrow the way inputs are combined for a different sensory task. No unit is assigned to “left” or “right”. A sound’s direction is represented by the pattern across the population.

\subsection{How vision changes the sound map}
Imagine the eye resting while one speaker moves on the left. A particular pattern of auditory units is active at the same time as a patch of the visual map. The head strengthens the connections from those units to the bearing of that patch. An unrelated movement can teach a wrong association. Over repeated encounters, the outcome depends on how reliably visible motion accompanies the sound source.

The update occurs when the eye is still, a sound is present and one location stands out visually. If s is the vector of auditory activity and v represents the selected visual location in head coordinates, the change in the connection matrix A is

\[\Delta A=0.02\,s\,v^{\mathsf T}-0.0005\,A.\]
The first term strengthens connections in proportion to activity at their two ends. The second lets older associations fade. The model also normalises the incoming weights at each bearing so that frequently visited locations do not dominate simply because they have accumulated larger weights. This is a simplified form of synaptic scaling (Turrigiano et~al.~1998).

\subsection{How the head chooses where to look}
The visual map contains 16 × 10 positions. At each position, the head measures how much the image has changed beyond what its own eye movement predicts. The sound map contributes activity at the corresponding location, adjusted for the current eye angle. Where the two signals agree, sound amplifies the visual response. This interaction draws on multisensory responses in the superior colliculus (Meredith \& Stein 1986). In darkness, sound alone drives the map.

Several locations may compete. In the superior colliculus, activity in one region can inhibit activity elsewhere (Munoz \& Istvan 1998). We approximate that competition by requiring the peak response to exceed a threshold based on four times the median and then sharply increasing the weight of the strongest responses. The threshold and the strength of competition are design choices.

Activity builds up before a rapid eye movement, or saccade, in the monkey superior colliculus (Munoz \& Wurtz 1995). The movement can reflect the average command of a population of active cells (Lee, Rohrer \& Sparks 1988). We combine these observations by accumulating each position’s contribution over four steps, or 0.2 s. The head then sends a weighted average of the learned commands as a 0.1 s burst. If no location stands out and fixation is weak, spontaneous saccades let the eye sample the scene.

\subsection{How a direction becomes a movement}
\begin{figure*}[t]
\centering
\includegraphics[width=0.84\linewidth]{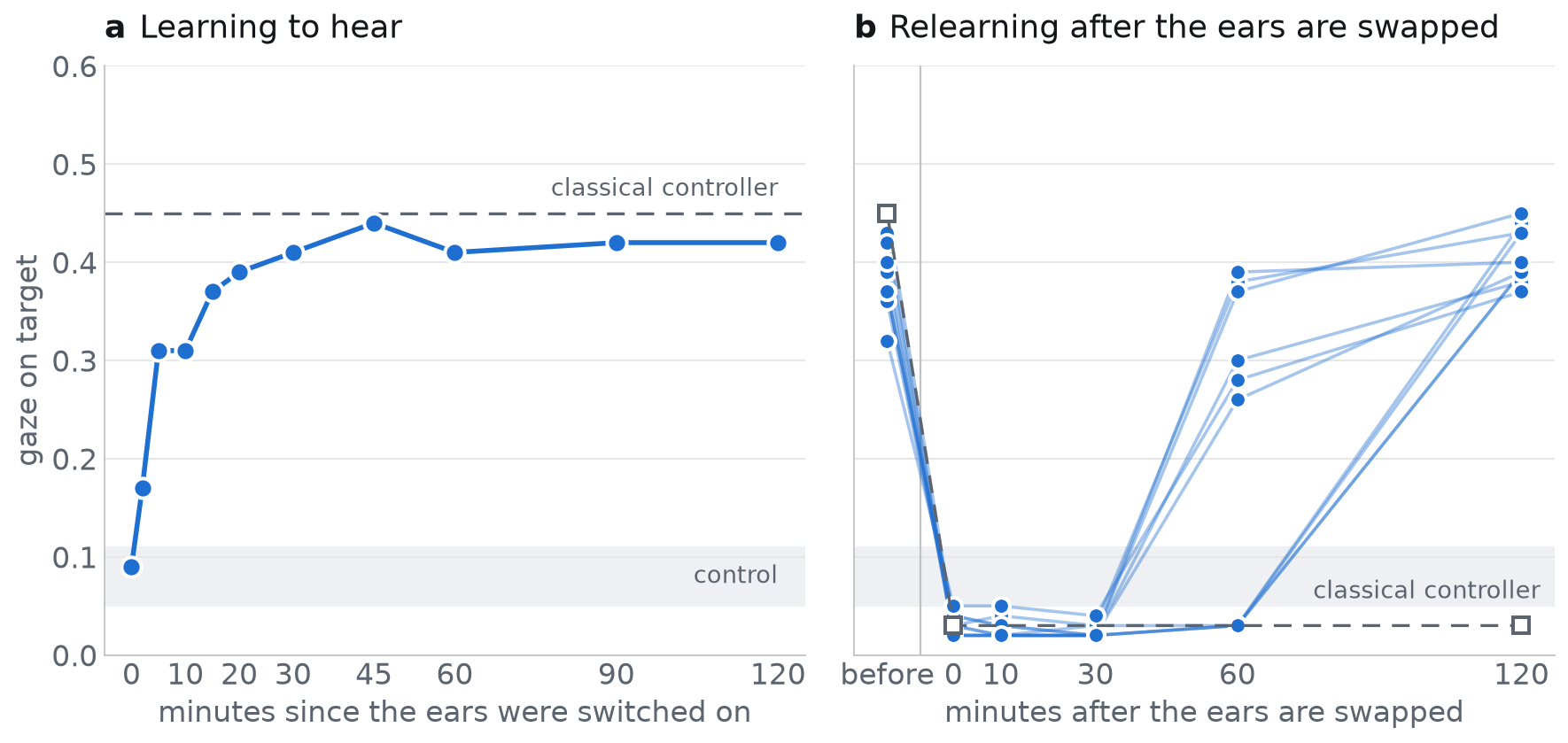}
\caption{Learning and relearning sound direction. (a) Mean gaze on target in three runs, measured in the dark from the moment hearing becomes available. (b) Each line follows one standard head after the microphone channels are exchanged. The grey band shows control scores. The dashed line marks the classical controller’s performance with normal wiring.}
\end{figure*}
At first, a command to look 15° to the left moves the eye only about 5°. To calibrate the command, the head needs to measure the displacement it actually produced. It can do so because even a stationary room moves across the image when the eye turns.

The principle of reafference describes how an animal can distinguish the sensory consequences of its own actions from changes in the world (von Holst \& Mittelstaedt 1950). Here a copy of the eye command goes to a forward model, a circuit that predicts how far the image will shift. If a bookshelf slides across the image by exactly the predicted amount, the head has little reason to look at it. A person moving past the bookshelf can still attract the eye.

What teaches the predictor? Pairs of motion detectors compare light at neighbouring positions across successive frames (Hassenstein \& Reichardt 1956). One detector favours motion to the left, its mirror favours motion to the right. On a still image the two responses cancel. After the predicted shift has been removed, any remaining motion is called retinal slip. The model uses this slip to adjust the contribution of recent motor commands to its next prediction.

\subsection{Calibrating a saccade}
If a visual target is repeatedly displaced during a saccade, subsequent human saccades change in amplitude (McLaughlin 1967). Our head also adjusts the size of its movements, but it has no external measurement of the target’s location. Instead it uses the forward model to estimate where its own commands took the eye.

Suppose a command intended to move the eye 15° consistently moves it 5°. That command gives the head useful evidence about how to move 5°. The motor map updates the entry for the displacement it achieved, moving that entry’s command one twentieth of the way towards the command just used. As the eye explores, each movement can calibrate a different part of the map.

\subsection{Keeping the speaker in view as the neck turns}
People can shift their gaze over a central range using the eyes alone. Larger shifts recruit the head (Stahl 1999). In our model the neck follows when the eye rests beyond a threshold. The neck learns its gain by comparing the command it sent with the turn it sensed at the joint. Section~7 examines how the threshold itself changes with fatigue.

As the neck turns left, the eye must turn right to keep the same point in view. In animals, retinal slip helps calibrate the vestibulo-ocular reflex that stabilises gaze during head movement (Miles \& Lisberger 1981). We use the neck command to predict the compensating eye movement. If the image still drifts systematically during a neck turn, the reflex adjusts its gain to reduce the correlation between the command and the residual slip (Dean, Porrill \& Stone 2002).

The forward model and the reflex thus use the same kind of sensory evidence for different purposes. One predicts the visual effect of an eye movement. The other moves the eye to cancel the visual effect of a neck turn. The reflex learns only when the eye is free of a saccade, which reduces interference from the eye’s own rapid movements.

\subsection{Training and testing}
Three targets walk and take turns speaking in a 6 × 5 × 3 m virtual room. MuJoCo renders the camera view. We use pyroomacoustics to transmit recorded speech to the microphones. Each head spends 30 simulated minutes with vision alone, then 30 minutes with vision and hearing. This sequence gives it time to calibrate movement before it begins to associate sounds with locations.

At each test we freeze learning and place the head in unfamiliar rooms, starting from two directions. We use the simulator’s speaker coordinates only for scoring. In the main test we switch off the camera. In the control we also replace the audio with sound from a different room. The control preserves the opportunity to turn towards a sound while breaking its link to the speaker we score.

\section{Finding the speaker in the dark}
We measure gaze on target as the fraction of speaking time during which the combined eye and neck direction is within 15° of the active speaker’s horizontal bearing. A score of 0.40 means four seconds on target for every ten seconds of speech. The measure includes both the time it takes to reach a speaker and how long the gaze stays there.

The standard head learns how far the eye can turn before the neck follows. An earlier version fixes this threshold at 15°. We report both versions separately because the controller comparisons and several changes to the body were tested only with the fixed threshold.

\subsection{What changed during the first hour?}
Before the standard heads had any experience, gaze on target with both senses was 0.09–0.17. To see what the head learned before it could follow a voice, we tracked the motor calibration directly in seven fixed-threshold runs. Initially the eye map commanded about one third of the required turn. After 30 minutes with vision alone it commanded 67–74\%, and by the end of the hour 91–98\%. The stabilising reflex, also initialised at one third strength, compensated for 82–97\% of the neck turn by the end.

After one hour, the ten standard heads spent about 41\% of speaking time looking towards the speaker with both senses available. With hearing alone, they still averaged 39\%, compared with 8\% when they heard an unrelated room. With vision alone, the average fell to about 16\% (range 13–19\%). For a trained head, switching off the camera had little effect on mean gaze on target. What if the head had never seen the room while it was learning?

In ten fixed-threshold heads raised in darkness, the motor map stayed near one third strength and the stabilising reflex barely changed. The neck still learned its gain because it could sense its own rotation. These heads scored 0.06–0.12 in the dark, at control levels, and sound triggered no saccades.

\begin{figure*}[t]
\centering
\includegraphics[width=0.84\linewidth]{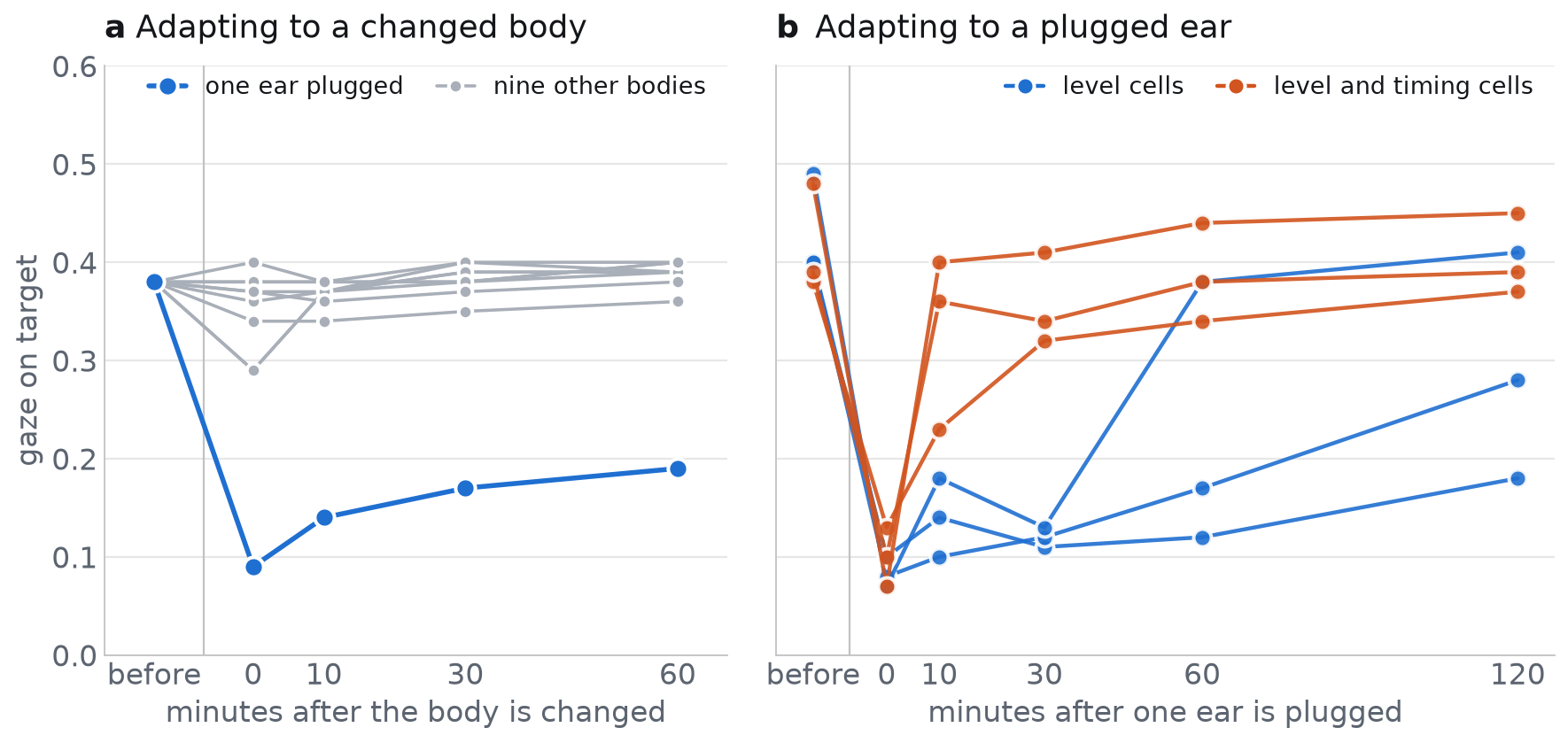}
\caption{Changes to the body and microphones. (a) Mean gaze on target with both senses for ten heads per change. Attenuating one microphone produced the largest sustained loss. (b) Three runs per condition compare heads using sound level alone with heads that also receive arrival-time differences.}
\end{figure*}
Ten more heads spent the whole hour with vision alone. They calibrated their movements but scored only 0.06–0.12 when tested by sound alone. Together the two groups separate learning how to move from learning where a sound is coming from. In this model, learning where to look requires both senses together.

The first useful associations appeared within minutes (Figure~2a). In three fixed-threshold runs, gaze on target rose from control levels to 0.30–0.32 after five minutes of audiovisual experience. In a larger set of 23 fixed-threshold runs, 22 reached 0.33–0.45 after the usual hour. One scored 0.14 despite well-calibrated movements.

Gaze on target combines two behaviours. The head must first turn towards a new speaker and then keep looking as the speaker moves. In four fixed-threshold heads tested in darkness, we measured the response to each onset of speech. When gaze started outside the 15° window, the head reached the speaker before speech ended in 57–76\% of cases, compared with 14–18\% for unrelated audio. On successful turns, median time to reach the speaker was 1.05–1.25 s across heads. The first saccade began much earlier, at a median of 0.15 s.

\subsection{Reversing the microphones}
We exchanged the left and right audio channels on each trained head. Nothing else changed. Between tests, the heads continued to see and hear the room, with the same learning rules as before. We gave them no indication that the wiring had changed.

Every standard head initially turned away from the speaker. Gaze on target fell to 0.02–0.05, below each head’s own control, and remained low through 30 minutes. At 60 minutes the group split. Six heads scored 0.26–0.39 while four still scored 0.03. By 120 minutes all ten exceeded the prespecified recovery threshold of 0.30, scoring 0.37–0.45 with a mean of 0.41 (Figure~2b).

The sound map changed in step with behaviour. Before the swap, the correlation between the map and the visual estimate of direction was positive in all ten heads (r = 0.60–0.81). Immediately afterwards it was negative (−0.67 to −0.40). At 60 minutes the sign of the correlation separated the six heads that had begun to recover from the four still looking away. By 120 minutes it was positive in all ten (0.57–0.80).

All ten fixed-threshold heads also recovered by 120 minutes. We then tested whether the old association was still available. In a follow-up using four trained heads and three room schedules per head, we restored the original wiring after recovery. All twelve runs fell back to 0.01–0.04. The heads behaved as if the new map had replaced the old one. Restoring the original wiring created a second calibration problem.

\subsection{Audiovisual plasticity and biological parallels}
In young barn owls, prisms shift the apparent location of a sound source while leaving the acoustic cues unchanged. Over weeks, the auditory map shifts towards the displaced visual location (Knudsen \& Knudsen 1989, Brainard \& Knudsen 1998). Reversing the microphones creates the complementary problem. The speaker stays in the same place in the image, but the acoustic pattern now points to the opposite side.

In both experiments, visual experience changes the direction assigned to a sound. In the simulated head, we can trace that change to the same local rule that first built the auditory map. Each time a sound coincides with visible motion, the rule strengthens the association with the observed bearing while older associations fade. The head needs no signal announcing that the wiring has changed.

Restoring the original wiring reveals a cost of this plasticity. All twelve runs initially failed to use a calibration that had once worked. In barn owls, sensitivity to visual displacement declines with age (Knudsen \& Knudsen 1990, Brainard \& Knudsen 1998). Our model keeps its learning rate constant. Could reducing plasticity as the map matures help a robot retain a reliable calibration through brief disruptions while still adapting to lasting changes?

\section{When the body changes}
\begin{table*}[t]
\caption{Mean gaze on target and range across ten matched sets of rooms, tested in the dark. “Reversed” shows performance immediately after the microphone swap. “After 2 h” reports the fixed-threshold head’s score after two hours of audiovisual experience with reversed channels. “No update” means the controller retained its original calibration. No separate two-hour score is reported for those controllers.}
\centering\small\renewcommand{\arraystretch}{1.22}
\begin{tabular*}{\linewidth}{@{\extracolsep{\fill}}llcccc@{}}
\toprule
\textbf{System} & \textbf{Given} & \textbf{Normal} & \textbf{Control} & \textbf{Reversed} & \textbf{After 2 h} \\\midrule
This head & Circuit in §2 & 0.39 (0.35–0.44) & 0.08 (0.05–0.11) & 0.02 (0.01–0.03) & 0.39 (0.36–0.42) \\
Oracle & True bearing & 0.67 (0.58–0.72) & N/A & N/A & N/A \\
Classical & Mic spacing, motor gains & 0.45 (0.40–0.52) & 0.09 (0.06–0.12) & 0.03 (0.01–0.07) & No update \\
Linear map & Labels, motor gains & 0.41 (0.36–0.46) & 0.08 (0.05–0.12) & 0.03 (0.01–0.04) & No update \\
Neural net & Labels, motor gains & 0.43 (0.40–0.46) & 0.08 (0.04–0.12) & 0.01 (0.00–0.02) & No update \\
\bottomrule
\end{tabular*}
\end{table*}
If the eye moves only half as far as it used to, the sound map can still point in the right direction while the gaze falls short. We tested ten changes separately on copies of ten fixed-threshold heads. We varied eye or neck strength, neck response time and mass, eye travel, microphone spacing and optical magnification. In the final condition we attenuated one microphone by 10 dB.

With both senses available, the group mean before each change was 0.38. After one hour, nine conditions had means within 0.03 of that baseline (Figure~3a). Some changes had little immediate effect. The weaker eye and weaker neck caused clear initial losses. Within ten minutes, nine of ten heads with the weaker eye and all ten with the weaker neck were within 0.05 of their own previous scores.

\subsection{Why a second sound cue helped}
Attenuating one microphone reduced the mean to 0.09, worse than switching off hearing entirely (0.16). After an hour the mean was still only 0.19. The head ordinarily uses differences in sound level to infer direction. A persistent bias in one channel therefore gives it misleading evidence about where to turn.

The attenuation left another cue intact. Sound still reached the nearer microphone first. To separate the two cues we added 32 coincidence units. Each responds when signals from the two ears align at a particular relative delay. Together they supply a pattern of activity that varies with arrival time, just as the original units supply a pattern that varies with relative level.

We repeated the experiment with three heads per condition. Both groups initially fell to control levels. All three heads with timing information then recovered, with most of the improvement in the first ten minutes (Figure~3b). None of the three using the level alone recovered fully within two hours.

Why did timing help only after further experience? To find out, we silenced one group of units at a time in copies of the same heads. Immediately after attenuation, gaze on target in the dark was 0.07-0.10 with both cues. With the level-sensitive units silenced, it rose to 0.26-0.35. The timing signal was already informative, but the combined map relied more heavily on level.

Over two hours, the share of map weight assigned to level fell from 63–65\% to 21–22\%. Yet when we silenced the timing units after one hour, the heads could again use level alone, scoring 0.24–0.40. The map had made two adjustments. It relied more on the intact timing cue and also learned to interpret the altered level differences.

\subsection{Learning the geometry of the neck}
A horizontal turn of the neck shifts the image less when the camera points upwards or downwards. At 60° elevation, geometry predicts half the shift seen at eye level. Can the head discover this relationship from image motion alone?

We gave the stabilising reflex five sets of initially identical weights, one per elevation range. This gave the reflex access to the gaze angle but supplied no formula for how much to compensate. The same slip signal trained each set of weights.

In three runs the reflex compensated for 0.99–1.12 times the neck turn at eye level and 0.38–0.48 times the turn at ±60° (Figure~4). The learned curve approximated the cosine relationship. This is a case where we can compare a property of the learned circuit directly with the geometry of the body. Gaze on target showed no consistent improvement, so the standard head uses a single set of weights.

\begin{figure}[t]
\centering
\includegraphics[width=0.94\linewidth]{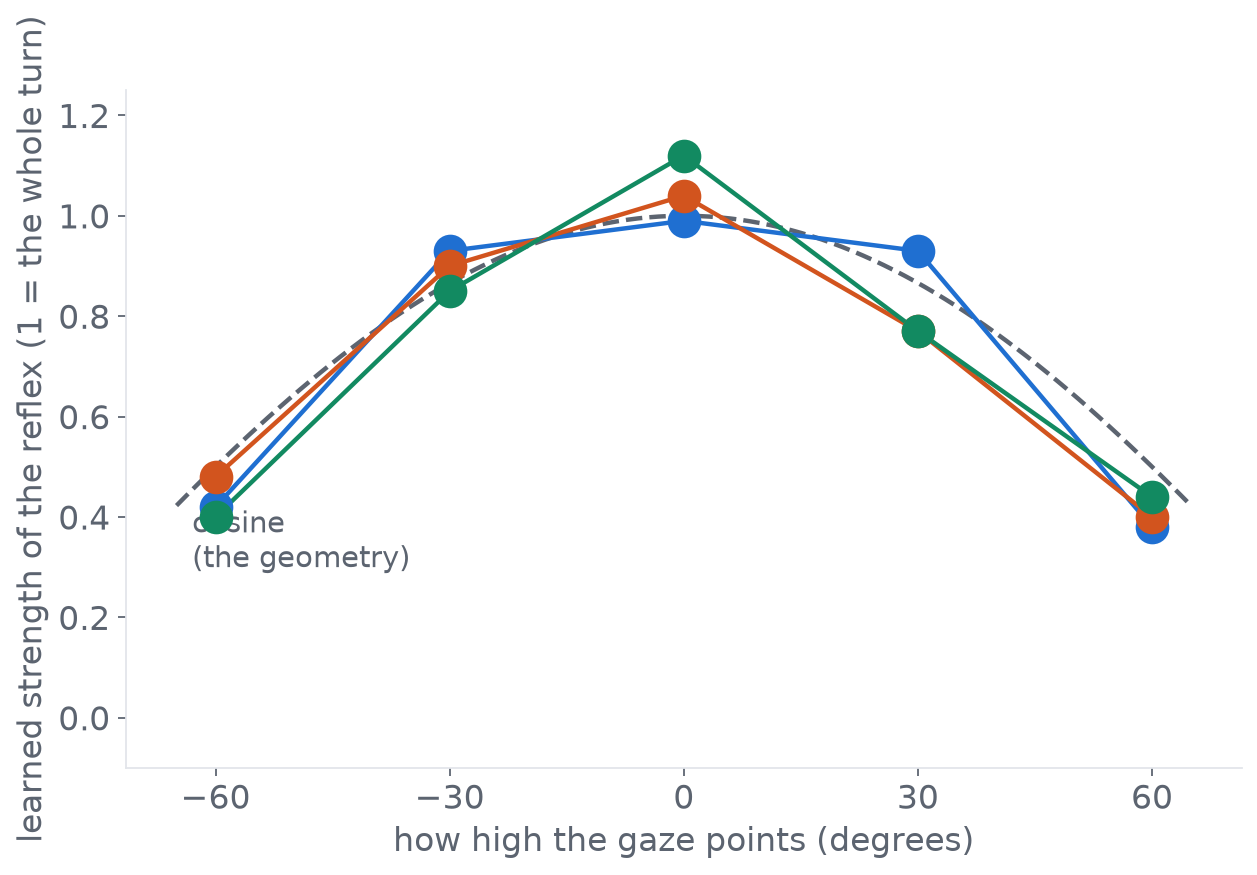}
\caption{Reflex gain as a function of gaze elevation. The three learned curves can be compared directly with the cosine predicted by the neck’s geometry. A gain of one means that the eye compensates for the full neck turn.}
\end{figure}
\section{How other controllers perform}
Under normal wiring, the classical controller scored higher in nine of ten room sets, averaging 0.45 against 0.39 for the head. It estimated the delay between microphones by generalised cross-correlation (Knapp \& Carter 1976) and converted delay to direction using known microphone spacing. Both supervised systems learned from true directions. All three baselines had calibrated motors and a perfect stabilising reflex.

Once we reversed the channels, the three baselines scored 0.00–0.07. Their implementations had no mechanism for updating the mapping during operation. The head initially made the same error, then recovered using the audiovisual experience available in the room.

The difference in steady performance also deserves explanation. In the four runs where we measured response times, the classical controller began moving sooner, at a median of 0.05–0.10 s. On successful turns it reached the speaker in 0.95–1.20 s, close to the head’s 1.05–1.25 s. The controller’s advantage was more apparent in keeping the gaze on the speaker once it arrived.

\subsection{Comparison with reinforcement learning}
We also tested agents that could continue learning after the swap. We trained agents with Proximal Policy Optimization (PPO) and Soft Actor-Critic (SAC) in Gymnasium using Stable-Baselines3 defaults. We used three seeds and two alternative rewards per seed. At every step the agent received either a binary indication that it was looking at the speaker or that signal minus gaze error. The agents shared the sensory inputs but lacked neck tilt and the stabilising reflex.

After one hour, PPO scored 0.32–0.47 in the dark across six runs (median 0.41). SAC scored 0.07–0.21. With ten hours of training and both senses available at test, PPO reached 0.48–0.57 in five of six runs, above the head’s one-hour scores of 0.37–0.46 for the same seeds.

We reversed the channels on the six PPO agents trained for one hour and continued training. At two hours after reversal, scores in the dark were 0.01–0.04 without reward and 0.02–0.11 with reward. With continued reward, three of six reached 0.30 by twelve hours. Two reached 0.19 and one scored 0.02.

PPO could therefore learn the original task and adapt to the reversal. The distinction is the feedback available during recovery. The head could use visible motion even when its gaze was far from the speaker. The agents and the head also differed in motor control and training schedule, so these experiments cannot isolate the effect of the learning rule alone.

\section{How small can the head be?}
We varied the number of positions in the visual map and the number of units encoding sound, keeping the rest of the head unchanged. We tested seven sizes from 64 to 756 units on the same ten training seeds per size, using the fixed threshold. We measured orienting after an hour. The microphone reversal experiment used 244 units, so this size comparison addresses initial learning only.

At 64 units, all ten scores were at or below 0.13, near control levels. At 84 units, nine of ten heads oriented by sound and the mean rose to 0.29. At 108 units it reached 0.33. From 172 to 756 units the means clustered between 0.35 and 0.37. Repeating six sizes with the learned threshold and three runs per size gave means within 0.03 of the corresponding fixed-threshold results.

\begin{figure}[htbp]
\centering
\includegraphics[width=1\linewidth]{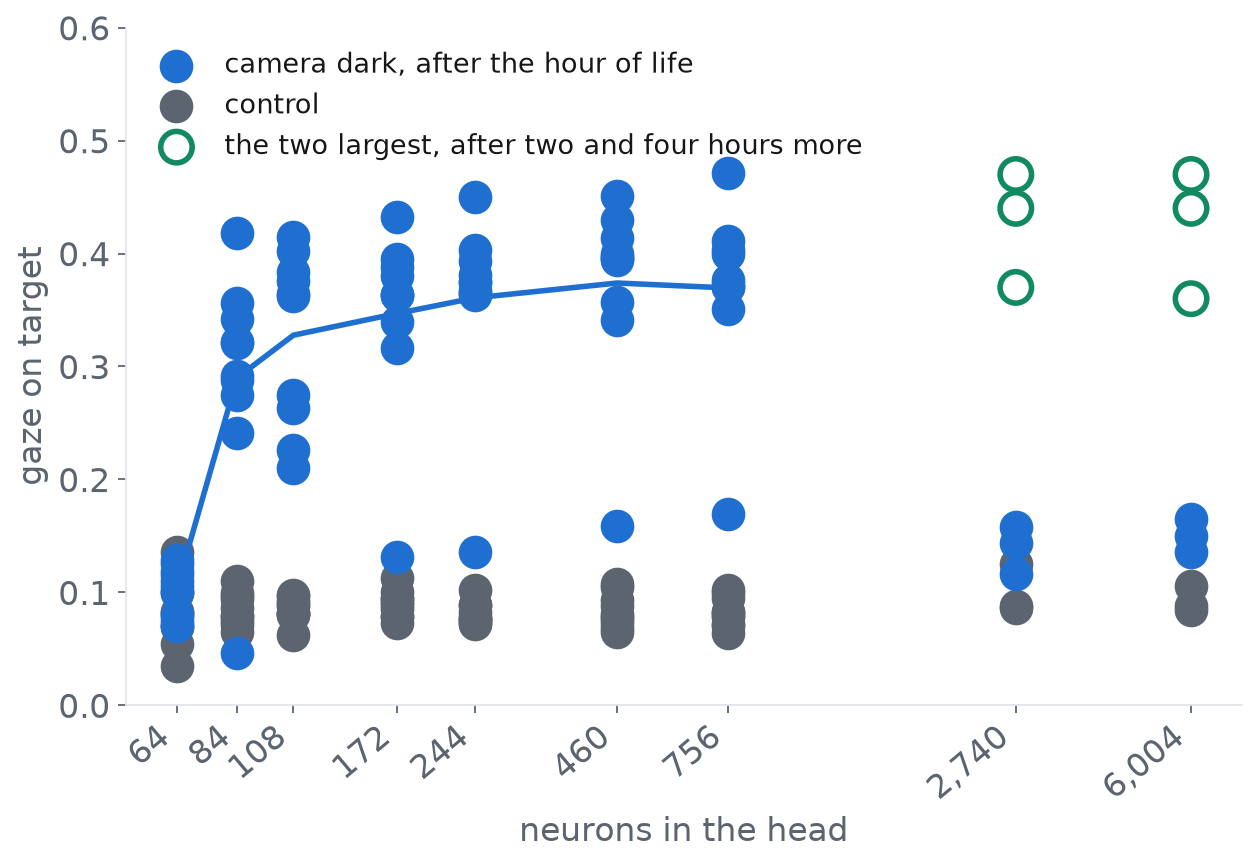}
\caption{Gaze on target in the dark by model size. Blue marks show performance with the correct audio and grey marks show controls. The smaller models had ten runs per size. Larger models had three. Open circles show results at 2,740 units after three hours and 6,004 units after five hours. The 10,548-unit model is discussed below.}
\end{figure}
Varying the two maps separately revealed two different constraints. With only 4 × 2 visual positions, the head rarely turned towards sound even when we increased the number of auditory units from four to sixteen. With 8 × 5 positions and only four auditory units, it turned frequently but aimed inconsistently. Each configuration had three runs. The 15° scoring window also makes the test demanding for a coarse map.

What happens if we keep adding units? At 2,740 and 6,004 units, all three runs per size were near control levels after one hour. The 2,740-unit head had learned only about half the required eye movement. Was it pointing in the right direction but falling short, or was the sound map itself still inaccurate?

We let the classical sound localiser drive the movements of the three 2,740-unit heads. Gaze on target rose from 0.12–0.16 to 0.32–0.42 in the dark. Even a partially calibrated eye could reach the speaker when given better directional information. These heads had 119 auditory bearings to calibrate in the same half hour the standard head had for 30. After two more hours of experience their scores reached 0.37–0.47 using their own hearing.

At 10,548 units only one of three runs exceeded 0.30 after the first hour. After five hours, all three scored 0.38–0.47 against controls of 0.08–0.09. Finer maps did not yield consistently more precise gaze. The size at which orienting appears depends on the time allowed for learning and on how the units are distributed.

\section{Sharing the work between eye and neck}
Two heads can spend the same time looking at a speaker while making very different demands on their motors. We asked whether the head could reduce neck fatigue by letting the eye travel farther before the neck begins to turn.

The biological starting point is interoception, the sensing of conditions within the body. Signals from different tissues carry information about different aspects of that state (Craig 2002). In the simulated neck, separate channels report effort, fatigue, an ache associated with sustained exertion, and heat. The fatigue model draws on Xia \& Frey Law (2008). These variables describe the state of a simulated motor.

Consider a speaker 20° to one side. With the threshold fixed at 15°, the neck follows the eye. If the threshold widens to 24°, the eye can handle the same shift alone. In the standard head, neck fatigue and simulated ache widen this range. Holding the eye near the edge of its orbit narrows it. The threshold starts at 15° and can vary from 5° to 24°. Neither adjustment uses the gaze score.

In ten runs per condition, the learned threshold widened to 20–24°. The neck spent 4.3\% of the time fatigued, compared with 16.7\% under the fixed threshold. Mean gaze on target in the dark was similar at 0.38 and 0.37, respectively (Figure~6).

In the ten standard heads used for the reversal experiment, the threshold ended at 23.7–24.0°. In this room the rule drove the threshold almost to its limit. Whether the same adjustment would protect a physical motor remains an open question. Simulated fatigue did not weaken the motors during these experiments.

\begin{figure}[htbp]
\centering
\includegraphics[width=1\linewidth]{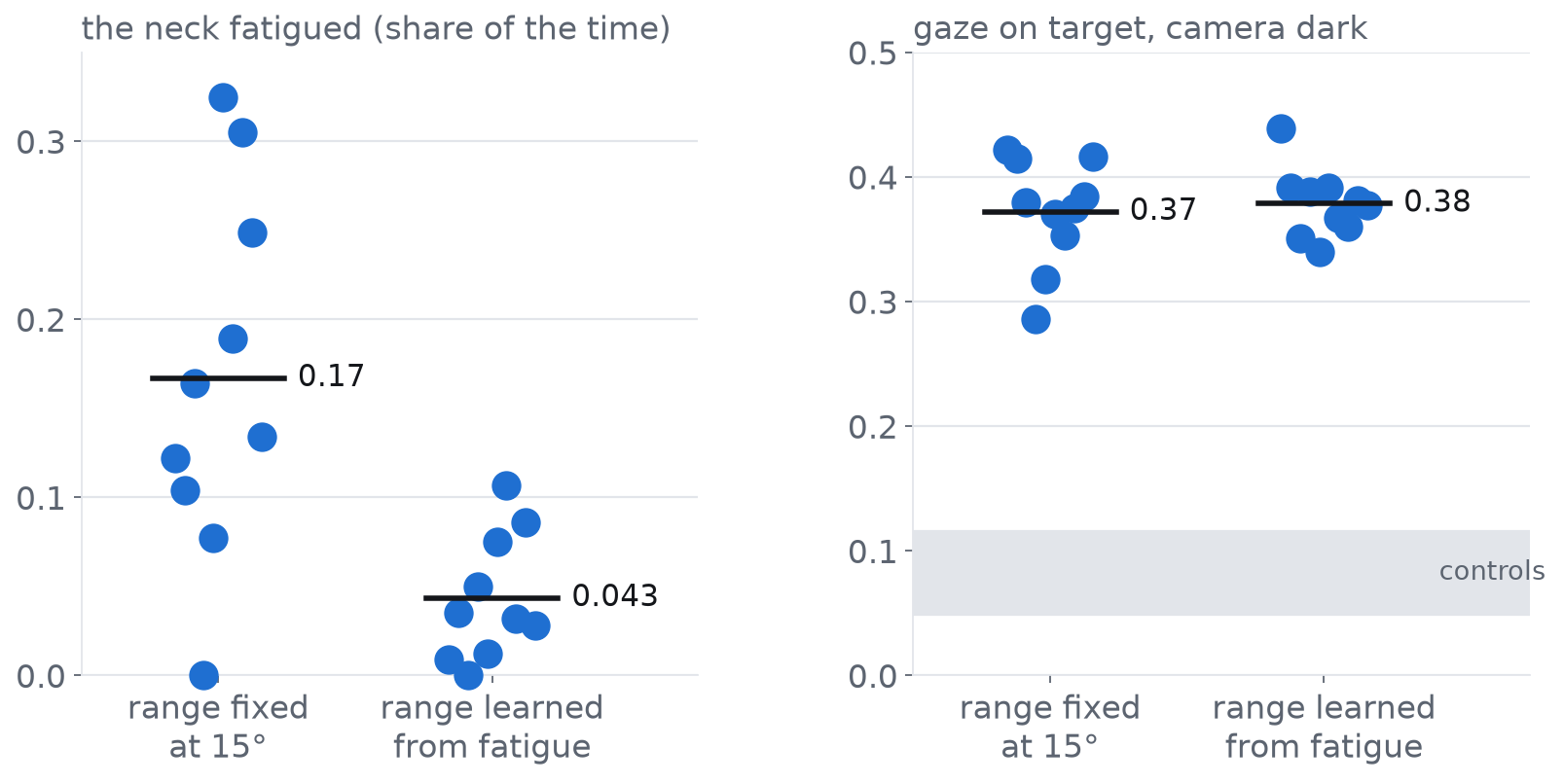}
\caption{Neck use and gaze accuracy. Each condition has ten runs. Learning when to recruit the neck reduced the fraction of time spent fatigued (left) while preserving gaze on target in the dark (right). Lines indicate means and the shaded band shows controls.}
\end{figure}
\section{Sim2Sim: Transfer beyond the training room}
We tested two sources of variation separately. First we changed how the simulated room looked while keeping its acoustics and motor dynamics fixed. Then we replaced the simulated scene with recorded sights and sounds from real rooms.

We trained five standard heads in MuJoCo and froze learning before testing them in Isaac Sim. With both senses, gaze on target was 0.37–0.46 in Isaac Sim, within 0.018 of the corresponding MuJoCo score for every head. Visual performance alone was low in both renderers (0.14–0.19). Since hearing was sufficient for much of the task, this comparison provides limited evidence about visual transfer. Both renderers used the same code for sound and movement.

In a separate experiment, the simulated head turned within 360° video and four-channel audio from STARSS23. Each run used 40 recordings for learning and eight held out for testing. Mean gaze on target in the dark was 0.33 for both versions of the head, with ten runs per version.

The mean hides an important difference from simulation. Seven of ten standard heads scored more than twice their own control. Two barely exceeded it, scoring 0.16 against 0.15 and 0.07 against 0.06. Eight of ten fixed-threshold heads exceeded twice their control. The weak runs differed between versions. We do not yet know which features of the recordings make calibration unreliable.

\section{What this means for robotics and Future work}
A robot that looks in the wrong direction can still gather evidence about where it should have looked. In this experiment, movements elsewhere in the image continued to teach the sound map while the old mapping was actively steering gaze away from the speaker. The reversal test separates a controller’s ability to use a calibration from its ability to replace one.

A test that removes a sensor only after learning can miss its most important contribution. In this task, vision taught the head how to move and where to look, while hearing supplied the main cue for choosing a speaker once the head was calibrated. A robot could therefore continue to perform well after losing its camera yet lose the visual feedback it would need to recalibrate after a later change in microphone wiring.

\newpage
Why was vision alone less effective? All three targets walk, so visible motion can draw the eye to a silent target. Speech gives a more direct cue to the behaviour we score. Model size may also matter, but increasing the number of units alone did not close the gap. After five hours, the three 10,548-unit heads scored 0.16–0.26 with vision alone and 0.38–0.47 with hearing alone. Whether visual circuits that distinguish speaking movements from other motion would give vision a larger role in guiding gaze remains an open question.

The head learns to localise sound horizontally. It cannot infer speaker height from these microphones, and its vertical error in darkness was 9–13°. We supplied the coordinate transformation, posture reflexes and rules for selecting a movement. The evidence for emergence concerns the calibration of these components within a designed orienting circuit. We measured recovery at scheduled tests over hours of simulated operation. The long-term stability of the maps remains unknown.

\subsection{From MuJoCo to a physical robot}
We plan to scale the architecture by adding biological mechanisms as new tasks demand them. At each stage we will test the predicted behaviour in MuJoCo, repeat the experiment in Isaac Sim for sim-to-sim validation and then test whether the behaviour transfers to a physical robot.

Stage 1 has reached the second step. The renderer comparison in Section~8 changed the image while keeping the sound and movement code constant. On a physical pan–tilt head, microphone noise, camera latency and motor response can all change together. To separate transfer from relearning, we plan to measure gaze on target as soon as the trained head is connected to the hardware. We will then reverse the microphones and repeat the recovery tests with the camera covered during each test and vision available between tests.

\subsection{Stage 2 brings the body into motion}
In Stage 1, looking in the right direction is enough, however far away the speaker is. A hunter that looks straight at prey can still miss if it strikes too soon. Stage 2 asks what vision contributes when the body must close the distance. The simulated hunter turns and advances in short bouts before striking, drawing on prey capture in larval zebrafish (Budick \& O’Malley 2000). Differences between the prey’s positions in the two eyes provide a cue to whether it is within reach.

In a \href{https://github.com/harrisonford/organic-learning/blob/main/docs/RESEARCH_LADDER_PREY.md}{preliminary Stage 2 experiment}, we expanded the 244-unit orienting head into a 458-unit binocular hunter. We compared it with a 436-unit version that estimated reach from the apparent size of the prey. Both used a built-in rule for triggering a strike. When prey fled from a fast approach, the binocular hunter caught more prey in all ten paired runs. Over four simulated hours, the median rose from 117 captures with one eye to 174 with two. This result suggests a role for binocular vision in judging reach. The Stage 2 study will also report what happens when the hunter learns when to strike from its own catches and misses.

\newpage
\section*{Code and experimental record}
\addcontentsline{toc}{section}{Code and experimental record}
The \href{https://github.com/harrisonford/organic-learning}{project repository} contains the model and test environments. The \href{https://github.com/harrisonford/organic-learning/blob/main/docs/PAPER_DATA_V2.md}{Stage 1 data record} gives per-run results, controls and predictions made before testing. The \href{https://github.com/harrisonford/organic-learning/blob/main/docs/EXPERIMENT_ORIENTING.md}{experiment log} documents design changes and unsuccessful variants. Separate records cover \href{https://github.com/harrisonford/organic-learning/blob/main/docs/RESEARCH_GYM.md}{reinforcement learning}, \href{https://github.com/harrisonford/organic-learning/blob/main/docs/RESEARCH_SIM2SIM.md}{renderer transfer}, \href{https://github.com/harrisonford/organic-learning/blob/main/docs/RESEARCH_NEUROGENESIS.md}{model size} and the \href{https://github.com/harrisonford/organic-learning/blob/main/docs/RESEARCH_CONNECTOME.md}{connectome experiments}. Recorded voices and real-room footage are excluded.

\section*{Statement on the use of AI}
\addcontentsline{toc}{section}{Statement on the use of AI}
The authors set the research questions and constraints, directed the work and take responsibility for the claims. Claude (Anthropic, Fable 5.2 and Opus 5.5 via Claude Code) wrote the model code, designed and ran experiments, recorded predictions and results, and drafted the manuscript. Its search agents located and checked the cited literature. GPT-6.3-Astra restructured and edited the manuscript and checked selected results against the experimental record.

\section*{References}
\addcontentsline{toc}{section}{References}
The \href{https://github.com/harrisonford/organic-learning/blob/main/docs/paper/REFERENCES_CHECKED.md}{reference audit} records the sources consulted, dates and verification method.

\begingroup\fontsize{9}{10.4}\selectfont
\refitem{Brainard \& Knudsen 1998, J Neurosci 18:3929 (sensitive periods for visual calibration of the auditory map in barn owls).}
\refitem{Budick \& O'Malley 2000, J Exp Biol 203:2565 (the larval zebrafish's swimming, turning and prey capture).}
\refitem{Caron, Ruta, Abbott \& Axel 2013, Nature 497:113 (random convergence of inputs in the fly's mushroom body).}
\refitem{Craig 2002, Nat Rev Neurosci 3:655 (the body's own afferents, kept apart by kind).}
\refitem{Dean, Porrill \& Stone 2002, Proc R Soc B 269:1895 (decorrelation control).}
\refitem{Goodman, Hall, Avery \& Lockery 1998, Neuron 20:763 (graded signals in the neurons of \textit{C.~elegans}).}
\refitem{Grothe, Pecka \& McAlpine 2010, Physiol Rev 90:983 (how mammals localise sound).}
\newpage
\refitem{Hassenstein \& Reichardt 1956, Z Naturforsch B 11:513 (the correlation detector).}
\refitem{von Holst \& Mittelstaedt 1950, Naturwissenschaften 37:464 (reafference).}
\refitem{Jay \& Sparks 1984, Nature 309:345 (auditory fields move with the eyes).}
\refitem{Knapp \& Carter 1976, IEEE Trans Acoust Speech Signal Process 24:320 (generalised cross-correlation).}
\refitem{Knudsen \& Knudsen 1989, J Neurosci 9:3306; 1990, J Neurosci 10:222 (sound localisation recalibrated by sight in young owls).}
\refitem{Knudsen \& Konishi 1978, Science 200:795 (the owl's neural map of auditory space); 1979, J Comp Physiol 133:13 (the cues of sound localisation).}
\refitem{Lee, Rohrer \& Sparks 1988, Nature 332:357 (the saccade as the average of the colliculus's active population).}
\refitem{Liu, Kidd, Dobosiewicz \& Bargmann 2018, Cell 175:57 (calcium action potentials in a neuron of \textit{C.~elegans}).}
\refitem{McLaughlin 1967, Percept Psychophys 2:359 (saccades recalibrated by the error seen after them).}
\refitem{Meredith \& Stein 1986, J Neurophysiol 56:640 (sight and sound joined in the cells of the colliculus).}
\refitem{Miles \& Lisberger 1981, Annu Rev Neurosci 4:273 (plasticity of the vestibulo-ocular reflex).}
\refitem{Munoz \& Istvan 1998, J Neurophysiol 79:1193 (lateral inhibition in the colliculus).}
\refitem{Munoz \& Wurtz 1995, J Neurophysiol 73:2313 (the colliculus's burst and build-up cells).}
\refitem{Rucci, Tononi \& Edelman 1997, J Neurosci 17:334; Rucci, Edelman \& Wray 1999, IEEE Trans Robot Autom 15:96 (the owl's map aligned by value-dependent learning, in simulation and on a robot).}
\refitem{Stahl 1999, Exp Brain Res 126:41 (the range of gaze the eyes cover alone).}
\refitem{Turrigiano, Leslie, Desai, Rutherford \& Nelson 1998, Nature 391:892 (synaptic scaling).}
\refitem{Xia \& Frey Law 2008, J Biomech 41:3046 (a three-compartment model of muscle fatigue).}
\endgroup
\end{document}